\ifdefined\XeTeXrevision\else\pdfoutput=1\fi
\ifdefined\XeTeXrevision\else\ifdefined\pdfminorversion\pdfminorversion=7\fi\fi
\documentclass[11pt]{article}

\usepackage[margin=0.87in]{geometry}
\usepackage[T1]{fontenc}
\usepackage[utf8]{inputenc}
\usepackage{microtype}
\usepackage{times}

\usepackage{amsmath,amssymb,amsfonts,mathtools}
\usepackage{booktabs}
\usepackage{multirow}
\usepackage{array}
\usepackage{tabularx}
\usepackage{makecell}
\usepackage{colortbl}

\usepackage{graphicx}
\usepackage{xcolor}
\usepackage{caption}
\usepackage{subcaption}
\usepackage{enumitem}
\usepackage{placeins}
\usepackage{hyperref}

\definecolor{accentblue}{HTML}{2B5B84}
\definecolor{accentteal}{HTML}{2A8C82}
\definecolor{rowhl}{HTML}{EEF4FA}
\definecolor{subhl}{HTML}{F1F7F6}

\hypersetup{
  colorlinks=true,
  linkcolor=accentblue,
  citecolor=accentteal,
  urlcolor=accentblue
}

\renewcommand{\arraystretch}{1.15}
\AtBeginDocument{\setlength{\abovedisplayskip}{5.5pt plus 1.5pt minus 1.5pt}\setlength{\belowdisplayskip}{5.5pt plus 1.5pt minus 1.5pt}}

\setlist[itemize]{leftmargin=1.4em,itemsep=2pt,topsep=3pt}

\newcommand{\pizerofive}{\texorpdfstring{\ensuremath{\pi_{0.5}}}{pi0.5}}
\newcommand{\dphat}{\ensuremath{\widehat{\Delta p}_{20}}}
\newcommand{\zaux}{\ensuremath{z_{\mathrm{aux}}}}
\newcommand{\zerolin}{\text{ZeroLinear}}
\newcommand{\hmlp}{Horizon\-Router\-MLP}
\newcommand{\htwenty}{Horizon-20}

\title{\vspace{-2.8em}\rule{\linewidth}{1.6pt}\\[0.4em]
\textbf{\Large GRACE-VLA: Geometry-Guided Rapid and Adaptive Contact-Aware\\Execution for Flow-Matching Vision-Language-Action Models}\\[0.25em]
\rule{\linewidth}{0.8pt}\vspace{-0.95em}}

\author{
  \textbf{Zhuolun Zhong}\quad
  \textbf{Fengyuan Zuo}\quad
  \textbf{Minquan Zhang} \\[0.2em]
  \textbf{Runchen Lin}\quad
  \textbf{Qixiang Jiang}\quad
  \textbf{Hao Li} \\[0.35em]
  Xiamen University \\[0.15em]
  {\small\texttt{\{bxizzl, 19720242203039, 22920242203514,}}\\[-0.15em]
  {\small\texttt{22920242203296, 22920242203251, lihow\}@stu.xmu.edu.cn}}
}
\date{\vspace{-2.2em}}

\renewenvironment{abstract}{%
  \begin{center}\vspace{-0.4em}\large\bfseries Abstract\end{center}%
  \vspace{-0.75em}%
  \begin{list}{}{\leftmargin=0.14in\rightmargin=0.14in\topsep=0pt\partopsep=0pt}\item\relax\normalsize%
}{%
  \end{list}\vspace{0.15em}%
}

\begin{document}
\maketitle

\vspace{-1.8em}
\begin{center}
  \includegraphics[width=0.91\textwidth]{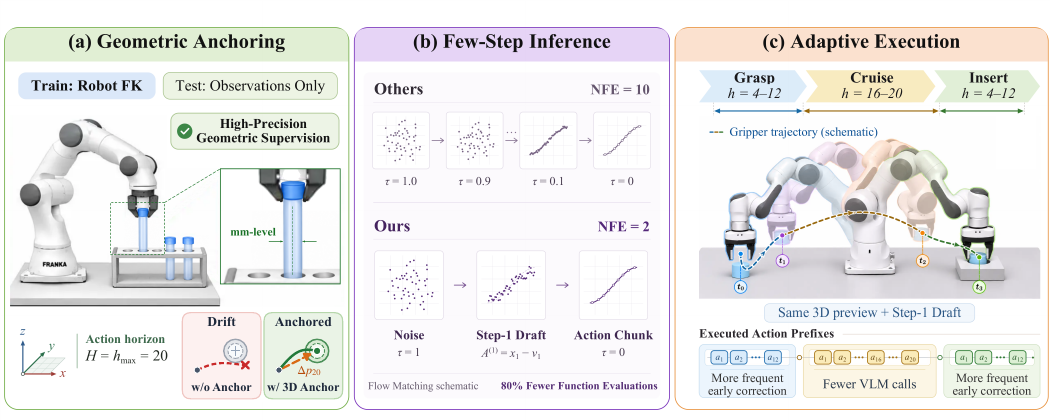}
  \vspace{-0.35em}
  \captionof{figure}{\textbf{Overview of GRACE-VLA's unified geometric guidance framework.} (a)~\emph{Geometric Anchoring}: offline robot forward-kinematics supervision aligned to $H{=}h_{\max}{=}20$ anchors contact precision from RGB observations alone. (b)~\emph{Few-Step Inference}: fixed low-NFE Euler denoising with $N{\in}\{1,2,4\}$ cuts action-expert calls by $80\%$ at $N{=}2$. (c)~\emph{Adaptive Execution}: CPU \hmlp{} reuses the 3D preview and step-1 draft to choose from $\mathcal{H}{=}\{4,8,12,16,20\}$, contracting to $h{\in}\{4,8,12\}$ near contact and extending to $h{\in}\{16,20\}$ in free-space cruise.}
  \label{fig:teaser}
\end{center}
\vspace{-0.45em}

\begin{abstract}
\noindent Flow-matching Vision-Language-Action (VLA) models largely address 3D grounding, fast denoising, and execution cadence in isolation: external 3D modules add latency and complicate short post-training, while few-step denoising hits a Vision-Language Model (VLM) prefill bottleneck under fixed horizons. We propose \textbf{GRACE-VLA}, a \textbf{unified geometric guidance} framework built around a single observation-only forward-kinematics anchor aligned to the adaptive horizon upper bound. Learned in 3,000 frozen-VLM steps without depth encoders or flow distillation, this anchor is injected via a zero-initialized additive residual to sharpen contact precision and stabilize few-step denoising from the first Euler step; at inference, a sub-millisecond CPU \hmlp{} reuses the same anchor with the step-1 Euler draft to contract horizons near contact and lengthen them in free space. Across SmolVLA and \pizerofive{}, GRACE-VLA ranks first overall among five baselines on \pizerofive{} RoboMimic ($0.50\,$ms head overhead) and improves four-seed Square success by \textbf{+5.25\,pp}. On ToolHang's \textbf{1.25\,mm} per-side clearance, zero-shot LIBERO-calibrated \hmlp{} sustains \textbf{+13.50\,pp} over fixed $h{=}10$ across four SmolVLA seeds while cutting VLM calls by over a third, and on default-seed Clean LIBERO \pizerofive{} reaches \textbf{5.52$\times$} speedup and \textbf{211.1\,Hz} amortized throughput at \textbf{98.25\%} success rate (\textbf{100\%} on LIBERO-Long) on a single RTX~4090.
\end{abstract}

\section{Introduction}
\label{sec:intro}

Recent advances in multimodal intelligence have extended multimedia understanding beyond passive perception toward embodied interaction, where Vision-Language-Action (VLA) models translate visual observations and language instructions into executable robotic actions. Achieving both real-time computational efficiency and fine-grained physical control, however, remains a central bottleneck as scaling Vision-Language Models (VLMs) for broad generalization pulls compute directly against closed-loop execution frequency.

In particular, contact-rich manipulation tasks such as nut assembly and millimeter-tolerance frame insertion demand fine-grained 3D spatial accuracy and responsive closed-loop replanning around contact boundaries. Flow-matching VLA policies~\cite{black2024pi0,intelligence2025pi05,shukor2025smolvla} pair a pretrained VLM prefix with a conditional flow-matching action expert~\cite{lipman2023flowmatching,liu2023rectifiedflow}, generating multi-step action chunks~\cite{zhao2023act,chi2023diffusionpolicy} from 2D RGB inputs. Lacking an explicit 3D spatial anchor, small per-step velocity biases compound into centimeter-scale drift across a chunk, while a fixed open-loop horizon $h$ rigidly trades VLM prefill compute in smooth cruise against timely corrective replanning near contact.

Denoising steps $N$ and execution horizon $h$ govern two complementary closed-loop efficiency axes~\cite{yang2026coupling}: $N$ controls per-chunk expert cost, whereas $h$ controls VLM prefill frequency and reactivity. Once $N$ drops to one or two steps, VLM prefill dominates chunk latency (e.g., $68.3\%$ of 1-NFE runtime on \pizerofive{}), capping pure step reduction while naive horizon lengthening degrades contact precision. As illustrated in Fig.~\ref{fig:teaser}, our central insight is that a single observation-only 3D geometric anchor aligned to the adaptive horizon upper bound $h_{\max}$ supplies a shared physical signal for both stages---anchoring action generation before denoising during post-training and guiding horizon selection online.

Unifying both stages is nontrivial because external depth encoders and multi-step control branches inflate latency or disrupt pretrained VLM--action alignment under short post-training, whereas internal or kinematic routers miss 3D drift whenever few-step trajectories remain locally smooth. Bridging both gaps requires an observation-only 3D readout that is lightweight, identity-preserving at initialization, and directly reusable as an online spatial probe. Crucially, this coupling is synergistic rather than additive: the same horizon-bound displacement anchor that suppresses open-loop spatial drift during post-training serves online as the reference endpoint for step-1 action-draft divergence, turning geometric supervision directly into a live contact-uncertainty radar.

We introduce \textbf{GRACE-VLA}, a \textbf{unified geometric guidance} framework combining horizon-aligned 3D anchoring (\zerolin{}) and \hmlp{} around a shared forward-kinematics anchor at $h_{\max}$ in 3,000 frozen-VLM steps without depth encoders or flow distillation. Our main contributions are:
\begin{itemize}
  \item \textbf{Horizon-Aligned 3D Anchoring via Identity-Preserving \zerolin{}:} An observation-only forward-kinematics readout at the adaptive horizon upper bound $h_{\max}$, injected via a zero-initialized additive residual at $0.50\,$ms overhead on \pizerofive{}, preserves pretrained alignment at initialization while sharpening contact precision, stabilizing few-step flow from $\tau{=}1$, and ranking first among five baselines on \pizerofive{} RoboMimic with \textbf{+5.25\,pp} four-seed Square and \textbf{+3.12\,pp} Hard-2 gains across all four seeds.
  \item \textbf{Anchor-Reusing Contact Radar:} A compact CPU \hmlp{} running in $0.09\text{--}0.16\,$ms over relative 3D anchor-to-draft divergence and step-1 kinematics---calibrated offline with 1:1 synthetic OOD pairing---transfers zero-shot to ToolHang's \textbf{1.25\,mm} clearance, sustaining \textbf{+13.50\,pp} over fixed $h{=}10$ across four SmolVLA seeds at $N{=}2$ with \textbf{36.1\%} fewer VLM calls while beating distribution-matched random routing by \textbf{+8.0\,pp} on a 200-episode paired timing control.
  \item \textbf{Cross-Scale Multi-Seed Validation and Orthogonal Acceleration:} Across SmolVLA and \pizerofive{}, four-seed validation lifts \pizerofive{} LIBERO-Long to \textbf{98.25\%} at $N{=}1$---\textbf{+2.75\,pp} over 1-NFE Vanilla across all four seeds with \textbf{23.5\%} fewer calls---translating into \textbf{5.52$\times$} speedup and \textbf{211.1\,Hz} amortized throughput at \textbf{98.25\%} default-seed Clean LIBERO success and \textbf{100\%} on LIBERO-Long on a single idle RTX~4090.
\end{itemize}

\section{Related Work}
\label{sec:related}

\textbf{3D Representations in VLAs.}
Generalist VLAs~\cite{kim2024openvla,black2024pi0,intelligence2025pi05,shukor2025smolvla} transfer semantics broadly from 2D visual prefixes yet remain sensitive to 3D drift in contact-rich tasks. Prior geometric and world-modeling policies incorporate point clouds~\cite{ze2024dp3,li2025pointvla}, 3D generative world models~\cite{zhen20243dvla}, implicit future latent alignment in FLARE~\cite{zheng2025flare}, or frozen monocular depth backbones such as SpatialVLA~\cite{qu2025spatialvla} (whose Ego3D encoding relies on frozen ZoeDepth~\cite{bhat2023zoedepth}, instantiated with frozen Depth Anything V2~\cite{yang2024depthanythingv2} in our controlled baseline), adding external parameters, memory, and visual distribution shift under short post-training. We eliminate external depth models by deriving metric 3D targets directly from offline robot forward kinematics.

\textbf{Action-Aligned 3D and 4D Supervision.}
Sensor-free geometric methods supervise 3D or 4D structure along robot trajectories. ELAN4D~\cite{he2026elan4d} attaches a ControlNet-style~\cite{zhang2023controlnet} residual branch paired with training-time 4D keypoint supervision; although the track decoder is removed at inference, retaining the control branch across every denoising step adds per-step latency and slows short post-training convergence in our re-implementation. CorridorVLA~\cite{corridorvla2026} applies sparse displacement anchors via a training-only corridor loss, avoiding inference overhead yet exposing no spatial latent or online geometric signal. By contrast, our horizon-aligned \zerolin{} predicts one forward-kinematics displacement strictly once per chunk, injects its latent via a zero-initialized additive residual rather than multiplicative FiLM or AdaLN~\cite{perez2018film,peebles2023dit}, and reuses the same readout for online routing.

\textbf{Action Chunking and Few-Step Flow Generation.}
Action chunking~\cite{zhao2023act,chi2023diffusionpolicy} mitigates compounding step errors, while test-time decoding methods such as Bidirectional Decoding~\cite{liu2025bid} and Real-Time Chunking~\cite{black2025rtc} improve inter-chunk coherence or asynchronous execution. Per-chunk denoising cost $N$ is lowered via consistency distillation~\cite{prasad2024consistencypolicy,gao2024manicm}, progressive self-distillation in SnapFlow~\cite{snapflow2026}, or high-noise timestep biasing~\cite{letitbesimple2026}, while recent analysis highlights coupling between $N$ and $h$~\cite{yang2026coupling}. However, distillation pipelines add dedicated teacher--student training stages and still leave VLM prefill cost untouched under fixed execution horizons; we instead preserve low-NFE fidelity through observation-side 3D anchoring without flow distillation and co-adapt $h$ at inference.

\textbf{Adaptive Execution Horizons.}
Adaptive execution methods dynamically select $h$ from policy-internal or kinematic signals: Phase-Aware Chunk Execution (PACE)~\cite{nie2026pace} detects kinematic speed valleys, AutoHorizon~\cite{wang2026autohorizon} inspects bidirectional action self-attention, Knowing When to Stop (KWS)~\cite{xu2026kws} tracks cross-attention entropy plateaus, Adaptive Action Chunking (AAC)~\cite{liang2026aac} estimates multi-sample action entropy, and ChunkTrust~\cite{huang2026chunktrust} scores intra- and inter-chunk consistency. However, attention-based selectors are sensitive to architectural masking, multi-sample entropy multiplies denoising cost, and purely kinematic rules miss 3D misalignment when low-NFE drafts remain locally smooth. We fix low $N$ per episode and route $h$ with a compact CPU MLP over relative 3D lookahead geometry and step-1 chunk kinematics, enabling single-sample zero-shot transfer without in-domain calibration.

\section{Method}
\label{sec:method}

\begin{figure}[t]
  \centering
  \includegraphics[width=0.88\textwidth]{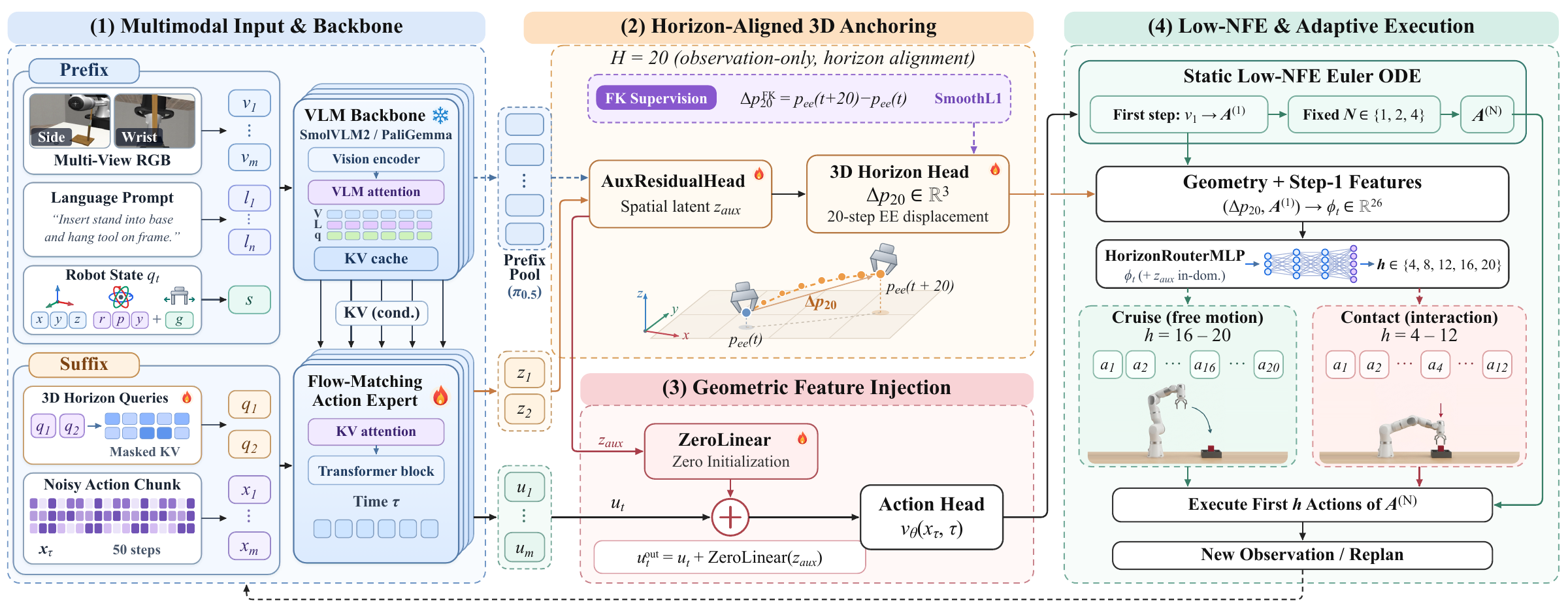}
  \caption{\textbf{Architecture of GRACE-VLA (\htwenty{} \zerolin{} and \hmlp{}).} Four modules spanning observation encoding, once-per-chunk 3D boundary anchoring, zero-initialized additive injection, and low-NFE adaptive horizon execution (detailed in Sec.~\ref{sec:prelim}).}
  \label{fig:arch}
\end{figure}

\subsection{Preliminaries and Framework Overview}
\label{sec:prelim}
Given multi-view RGB images $I_t$, a language instruction $\ell$, and proprioceptive state $q_t$, a flow-matching VLA encodes the observation prefix $o_t=(I_t,\ell,q_t)$ once per chunk into a VLM KV cache and integrates the conditional velocity field $v_\theta(x_\tau,\tau \mid o_t)$ from Gaussian noise $x_1\sim\mathcal{N}(\mathbf{0},I)$ via $N$-step Euler integration $x_{\tau-\Delta\tau}=x_\tau-\Delta\tau\,v_\theta(x_\tau,\tau\mid o_t)$ ($\Delta\tau=1/N$) to produce a $C$-step action chunk $A\in\mathbb{R}^{C\times d}$ ($C{=}50$). Executing the first $h\in\mathcal{H}=\{4,8,12,16,20\}$ actions open-loop (up to $h_{\max}{=}20$) defines a two-axis efficiency budget $(N,h)$: per-step amortized latency scales as $(T_{\mathrm{prefill}} + N\,T_{\mathrm{step}})/h$, so compressing $N$ alone soon hits the $T_{\mathrm{prefill}}/h$ floor unless $h$ is adaptively extended whenever contact risk is low.

\pagebreak[4]
Fig.~\ref{fig:arch} illustrates the four-module pipeline of GRACE-VLA. In \textbf{(1)~Multimodal Input \& Backbone}, the frozen VLM backbone (SmolVLM2 or PaliGemma) encodes multi-view RGB, language, and proprioception into a cached prefix representation conditioning the trainable flow-matching action expert alongside noisy action tokens $x_\tau$. In \textbf{(2)~Horizon-Aligned 3D Anchoring}, an observation-only branch reads out a spatial latent $\zaux$ and predicts the end-effector displacement $\dphat\in\mathbb{R}^3$ at $H{=}h_{\max}{=}20$ (\textbf{\htwenty{}}) strictly once per chunk under offline SmoothL1 forward-kinematics supervision.

In \textbf{(3)~Geometric Feature Injection}, $\zaux$ is added to the action expert hidden state $u_t$ before velocity readout via the zero-initialized linear projection \zerolin{}. Finally, in \textbf{(4)~Low-NFE \& Adaptive Execution}, fixed low-NFE Euler integration with $N{\in}\{1,2,4\}$ runs alongside CPU \hmlp{}, which maps $(\dphat, A^{(1)})\!\to\!\phi_t$---augmented with $\zaux$ in-domain---to select $h\in\mathcal{H}=\{4,8,12,16,20\}$ online, contracting to $h{\in}\{4,8,12\}$ near contact and extending to $h{\in}\{16,20\}$ during free-space cruise. Throughout, displacements are normalized by $\sigma_p$, post-training updates only the action expert and geometric head with the VLM frozen, and all hyperparameters are consolidated in Table~\ref{tab:app_hyper} of Appendix~\ref{app:hyper}.

\subsection{Training-Time 3D Boundary Anchor}
\label{sec:h20_anchor}
Using only robot forward kinematics over demonstration trajectories---computed offline on CPU in seconds with zero object poses or depth sensors---we define the horizon-aligned end-effector displacement target:
\begin{equation}
  \Delta p_{H}^{\mathrm{FK}}(t) = p_{\mathrm{ee}}\!\left(\min(t + H,\; T - 1)\right) - p_{\mathrm{ee}}(t) \in \mathbb{R}^3.
  \label{eq:h20}
\end{equation}
Setting $H{=}h_{\max}$ aligns $\Delta p_{H}^{\mathrm{FK}}$ with the spatial integral of the maximum executable chunk prefix. This alignment anchors the furthest open-loop boundary within a single manipulation sub-phase, balancing the short-horizon myopia of small $H$ against the cross-phase multimodality of overly long lookahead horizons.

\subsection{Observation-Only Readout and \zerolin{} Injection}
\label{sec:zerolin}
To prevent action leakage and execute geometry readout strictly \emph{once} per chunk outside the denoising loop, the spatial latent $\zaux$ and displacement prediction $\dphat\in\mathbb{R}^3$ depend solely on the observation prefix $o_t$:
\begin{equation}
  \zaux = \mathrm{MLP}_{\mathrm{geo}}\!\Big(\mathrm{Attn}\!\big(Q_{\mathrm{geo}},\, K_{\mathrm{vlm}}(o_t),\, V_{\mathrm{vlm}}(o_t);\, M_{\mathrm{iso}}\big)\Big), \qquad \dphat = W_p \zaux + b_p,
  \label{eq:readout}
\end{equation}
where $Q_{\mathrm{geo}}$ denotes learnable spatial queries and $M_{\mathrm{iso}}$ blocks attention to noisy action or state-suffix tokens. On SmolVLA, two spatial queries attend strictly to the frozen VLM KV cache under $M_{\mathrm{iso}}$; on \pizerofive{}, 4-head cross-attention pools masked PaliGemma prefix tokens directly (details in Appendix~\ref{app:hyper}).

We inject $\zaux$ into the action expert hidden state $u_t$ before the final velocity head through a zero-initialized additive residual:
\begin{equation}
  u_t^{\mathrm{out}} = u_t + \zerolin{}(\zaux),\qquad W_{\mathrm{inj}}^{(0)} = \mathbf{0},\;\; b_{\mathrm{inj}}^{(0)} = \mathbf{0},
  \label{eq:zerolin}
\end{equation}
and jointly optimize $\mathcal{L}_{\mathrm{total}} = \mathcal{L}_{\mathrm{FM}} + \lambda_{\mathrm{aux}}\mathcal{L}_{\mathrm{aux}}$, with $\mathcal{L}_{\mathrm{aux}} \triangleq \mathcal{L}_{\mathrm{SmoothL1}}(\dphat/\sigma_p, \Delta p_{20}^{\mathrm{FK}}/\sigma_p)$, under a short post-training budget with a frozen VLM backbone (Table~\ref{tab:app_hyper}).

\textbf{Design Rationale and Identity-Preserving Initialization.}
Two structural properties make Eq.~\eqref{eq:readout}--\eqref{eq:zerolin} particularly effective under short post-training budgets and low-NFE inference. First, because $\zaux(o_t)$ is independent of Gaussian noise $x_\tau$ and denoising time $\tau$, its injected residual $\zerolin{}(\zaux)$ is computed once per chunk and already anchors the initial flow direction at $\tau{=}1$, suppressing few-step Euler drift without flow distillation.

Second, zero initialization preserves the pretrained policy identically at step~0: with $W_{\mathrm{inj}}^{(0)}{=}\mathbf{0}$ and $b_{\mathrm{inj}}^{(0)}{=}\mathbf{0}$, the initial forward pass satisfies $u_t^{\mathrm{out}}{=}u_t$ and the initial flow-matching gradient into the geometric readout vanishes ($\nabla_{\zaux}\mathcal{L}_{\mathrm{FM}}\big|_{0}{=}(W_{\mathrm{inj}}^{(0)})^\top g{=}\mathbf{0}$, where $g{=}\nabla_{u_t^{\mathrm{out}}}\mathcal{L}_{\mathrm{FM}}$). Although $\nabla_{W_{\mathrm{inj}}}\mathcal{L}_{\mathrm{FM}}{=}g\zaux^\top$ is generally nonzero from the first update---so both losses jointly adapt the residual pathway thereafter rather than via a hard staged gate---starting from zero keeps the injected residual small early in post-training, avoiding the immediate representation shock of random initialization or multiplicative FiLM/AdaLN scaling~\cite{perez2018film,peebles2023dit}.

\subsection{Inference-Time 3D Predictive Radar}
\label{sec:router}
After the first Euler step $v_1 = v_\theta(x_1, 1 \mid o_t)$ yields the one-step action draft $A^{(1)} = x_1 - v_1$, we integrate its first $h_{\max}$ calibrated metric translation increments $\Delta a^{(1)}_{j,\,1:3} = s_{\mathrm{pos}}\,\mathrm{clip}(a^{(1)}_{j,\,1:3}, -1, 1)$ ($s_{\mathrm{pos}}{=}0.012\,$m/unit) into a relative end-effector trajectory and compute the step-1 anchor--draft consistency residual:
\begin{equation}
  \tilde{p}_k = \sum_{j=0}^{k-1} \Delta a^{(1)}_{j,\,1:3}\;\;(1 \le k \le h_{\max}), \qquad r_1 = \frac{\|\tilde{p}_{h_{\max}} - \dphat\|_2}{\sigma_p}.
  \label{eq:r1}
\end{equation}
Intuitively, $r_1$ acts as a live contact-uncertainty probe: during smooth free-space transport, the step-1 draft agrees with the observation-side 3D anchor ($r_1$ small), whereas near tight grasping or insertion, multimodal ambiguity pulls $A^{(1)}$ away from $\dphat$ ($r_1$ spikes). From $\dphat$ and $A^{(1)}$, we extract a relative descriptor $\phi_t \in \mathbb{R}^{26}$ covering four physical groups---\emph{3D boundary anchor}, \emph{geometry and step-1 consistency}, \emph{speed and velocity troughs}, and \emph{curvature, gripper transitions, and rotation} (Appendix~\ref{app:hyper}, Table~\ref{tab:app_geo}).

With VLA weights frozen, we calibrate CPU \hmlp{} offline on episode-disjoint Clean and synthetic OOD LIBERO frames without extra rollouts. For each frame and candidate $h \in \mathcal{H}$, we score counterfactual prefix error of $A^{(1)}$ ($a^{(1)}_{k,1:6}$, $g^{(1)}_k$) against demonstrations $(\Delta p^{\mathrm{GT}}_{1:h}, a^{\mathrm{GT}}_{0:h-1}, g^{\mathrm{GT}}_{0:h-1})$:
\begin{equation}
  \mathrm{err}(h) = \tilde{c}_{\mathrm{pos}}(h) + 0.5\,\tilde{c}_{\mathrm{act}}(h) + 2.5\,c_{\mathrm{grip}}(h),
  \label{eq:err_h}
\end{equation}
where $c_{\mathrm{pos}}(h) = \max_{1\le k\le h}\|\tilde{p}_k - \Delta p^{\mathrm{GT}}_k\|_2$ captures worst-case 3D spatial drift, $c_{\mathrm{act}}(h) = \frac{1}{h}\sum_{k=0}^{h-1}\|a^{(1)}_{k,1:6} - a^{\mathrm{GT}}_{k,1:6}\|_2^2$ measures 6-DoF action fidelity, $c_{\mathrm{grip}}(h) = \frac{1}{h}\sum_{k=0}^{h-1}\mathbb{I}[\operatorname{sgn}(g^{(1)}_k)\neq\operatorname{sgn}(g^{\mathrm{GT}}_k)] \in [0,1]$ penalizes missed gripper transitions, and $\tilde{c}_{\mathrm{pos}}(h), \tilde{c}_{\mathrm{act}}(h)$ are normalized by their clean training-split medians at $h{=}12$. We train \hmlp{} to minimize expected counterfactual drift plus amortized VLM call cost:
\begin{equation}
  \mathcal{L}_{\mathrm{router}}(\psi) = \mathbb{E}\!\left[\sum_{h\in\mathcal{H}} p_\psi(h\mid \xi_t)\!\left(\mathrm{err}(h)+\lambda\frac{10}{h}\right)\right] - \beta\,\mathbb{E}\!\left[\mathcal{E}\!\left(p_\psi(\cdot\mid \xi_t)\right)\right],
  \label{eq:router}
\end{equation}
where $\mathcal{E}(\cdot)$ denotes Shannon entropy and $(\lambda, \beta)$ are fixed calibration weights (Appendix~\ref{app:hyper}).

Crucially, we decouple in-domain and zero-shot inputs: in-domain LIBERO evaluation uses $\xi_t = (\tilde{\phi}_t, \zaux)$ to exploit visual context, whereas zero-shot cross-benchmark transfer (LIBERO $\to$ RoboMimic) relies purely on standardized relative geometry $\xi_t = \tilde{\phi}_t$ without $\zaux$, preventing backbone- and scene-specific latent shift.

\subsection{Online Execution}
\label{sec:online}
\newcounter{algctr}\refstepcounter{algctr}\label{alg:online}%
Algorithm~\ref{alg:online} summarizes online closed-loop inference for GRACE-VLA. Each episode fixes a low denoising budget ($N{=}1$ on \pizerofive{} LIBERO; $N\in\{2,4\}$ on SmolVLA RoboMimic) and adapts only the execution horizon $h^*$ per replanning cycle. Crucially, both the VLM prefix and the 3D anchoring readout execute strictly once per chunk, and when $N{\ge}2$ the step-1 velocity $v_1$ used to form the router's draft $A^{(1)}$ is reused bit-exact for the remaining $N{-}1$ Euler steps---incurring zero redundant neural function evaluations.

\begin{figure}[h!]
\centering
\footnotesize
\renewcommand{\arraystretch}{1.07}
\begin{tabular}{@{}p{0.96\textwidth}@{}}
\toprule
\textbf{Algorithm~\ref{alg:online}: GRACE-VLA Online Closed-Loop Execution} \\
\midrule
\textbf{Input:} Frozen VLM prefix, action expert $v_\theta$, 3D head, CPU \hmlp{} $f_\psi$, fixed $N \in \{1,2,4\}$, candidates $\mathcal{H}=\{4,8,12,16,20\}$. \\
\textbf{1.} Encode current observation $o_t=(I_t,\ell,q_t)$ once to obtain VLM KV cache $(K_{\mathrm{vlm}}, V_{\mathrm{vlm}})$. \\
\textbf{2.} Compute observation-only 3D readout $(\zaux, \dphat)$ via Eq.~\eqref{eq:readout} and cache $\delta_{\mathrm{inj}} = \zerolin{}(\zaux)$ once. \\
\textbf{3.} Sample $x_1 \sim \mathcal{N}(\mathbf{0}, I)$, evaluate step-1 velocity $v_1 = v_\theta(x_1, 1 \mid K_{\mathrm{vlm}}, V_{\mathrm{vlm}}, \delta_{\mathrm{inj}})$, and form draft $A^{(1)} = x_1 - v_1$. \\
\textbf{4.} Integrate $\tilde{p}_{1:h_{\max}}$, compute residual $r_1$ (Eq.~\eqref{eq:r1}) and descriptor $\phi_t \in \mathbb{R}^{26}$, standardize $\tilde{\phi}_t = (\phi_t - \mu_\phi)/\sigma_\phi$, and set $\xi_t = (\tilde{\phi}_t, \zaux)$ in-domain or $\xi_t = \tilde{\phi}_t$ zero-shot. \\
\textbf{5.} Select horizon $h^* = \mathcal{H}[\arg\max_c f_\psi(\xi_t)_c]$ on CPU ($0.09\text{--}0.16\,$ms). \\
\textbf{6.} \textbf{If} $N{=}1$: set $A^{(N)} \leftarrow A^{(1)}$. \textbf{Else}: reuse $v_1$ bit-exact for step $x_{1-\Delta\tau} = x_1 - \Delta\tau\,v_1$ ($\Delta\tau{=}1/N$) and run remaining $N{-}1$ Euler steps reusing $(K_{\mathrm{vlm}}, V_{\mathrm{vlm}}, \delta_{\mathrm{inj}})$ to obtain $A^{(N)}$. \\
\textbf{7.} Execute action prefix $A^{(N)}_{0:h^*-1}$ open-loop, advance environment $h^*$ steps, and repeat until episode termination. \\
\bottomrule
\end{tabular}
\end{figure}

\section{Experiments}
\label{sec:exp}

\subsection{Experimental Setup}
\label{sec:protocol}
We evaluate contact-rich manipulation and zero-shot routing on RoboMimic PH~\cite{mandlekar2021robomimic} across Lift, Can, Square, and ToolHang, where Hard-2 averages Square and ToolHang and ToolHang imposes a \textbf{1.25\,mm per-side insertion clearance}. We further evaluate $2{\times}2$ acceleration and low-NFE robustness across all four suites of Clean LIBERO~\cite{liu2023libero} on both the 0.45B-parameter SmolVLA and 4.15B-parameter \pizerofive{} backbones. Within each backbone, all methods share identical base checkpoints, 3,000-step post-training budgets, and unseen test rollouts, with primary precision, zero-shot routing, and low-NFE claims further validated across four independent post-training seeds (Sec.~\ref{sec:multiseed}). Detailed evaluation protocols, seed assignments, statistical tests, hyperparameters, descriptor definitions, and RTX~4090 profiling rules are consolidated in Appendices~\ref{app:hyper}--\ref{app:baselines}.

\subsection{RoboMimic PH Success Rate Across Two Backbones}
\label{sec:rm_prec}
\begin{table}[t]
\centering
\caption{RoboMimic PH 4-task success rate across SmolVLA and \pizerofive{} at $N{=}10, h{=}10$ after 3,000 post-training steps; per-backbone same-host pure-idle RTX~4090 SDPA latencies (Host~B for SmolVLA, Host~A for \pizerofive{}; Table~\ref{tab:app_prof}). Hard-2 averages Square and ToolHang. Within each backbone's success columns, \textbf{bold}: best; $^*$: second-best.}
\label{tab:robomimic}
\footnotesize
\renewcommand{\arraystretch}{0.98}
\setlength{\tabcolsep}{5.2pt}
\begin{tabular}{lcccccccc}
\toprule
Method ($N{=}10, h{=}10$) & Steps & Lift & Can & Square & \textbf{ToolHang} & \textbf{Hard-2} & \textbf{Avg} & Chunk (ms) \\
\midrule
\multicolumn{9}{l}{\emph{\textbf{SmolVLA} --- multi-task base initialization, 100 eps/task}} \\
Multi-Task Base & 0 & 92 & \textbf{90} & 25 & 27 & 26.0 & 58.50 & 172.4 \\
Vanilla FT & +3k & 93 & \textbf{90} & \textbf{32} & 25 & 28.5 & 60.00$^*$ & 172.4 \\
ELAN4D~\cite{he2026elan4d} & +3k & 86 & 71 & 24 & 16 & 20.0 & 49.25 & 229.0 \\
SpatialVLA-Ego3D (ctrl.)~\cite{qu2025spatialvla} & +3k & 94$^*$ & \textbf{90} & 27$^*$ & 27 & 27.0 & 59.50 & 187.0 \\
CorridorVLA~\cite{corridorvla2026} & +3k & \textbf{95} & 85 & \textbf{32} & \textbf{35} & \textbf{33.5} & \textbf{61.75} & 173.4 \\
\rowcolor{rowhl}
\textbf{\htwenty{} \zerolin{} (Ours)} & \textbf{+3k} & 92 & 89$^*$ & \textbf{32} & 34$^*$ & 33.0$^*$ & \textbf{61.75} & 189.4 \\
\midrule
\multicolumn{9}{l}{\emph{\textbf{\pizerofive{}} --- multi-task base initialization, 100 eps/task}} \\
Multi-Task Base & 0 & \textbf{100} & 91 & 32 & 3 & 17.5 & 56.50 & 279.6 \\
Vanilla FT & +3k & \textbf{100} & 95 & 31 & 6$^*$ & 18.5 & 58.00 & 279.6 \\
ELAN4D~\cite{he2026elan4d} & +3k & \textbf{100} & 96$^*$ & \textbf{39} & 5 & 22.0$^*$ & 60.00$^*$ & 361.0 \\
SpatialVLA-Ego3D (ctrl.)~\cite{qu2025spatialvla} & +3k & 99$^*$ & 95 & 36 & 1 & 18.5 & 57.75 & 282.8 \\
CorridorVLA~\cite{corridorvla2026} & +3k & \textbf{100} & 94 & 30 & 1 & 15.5 & 56.25 & 278.3 \\
\rowcolor{rowhl}
\textbf{\htwenty{} \zerolin{} (Ours)} & \textbf{+3k} & \textbf{100} & \textbf{97} & 38$^*$ & \textbf{8} & \textbf{23.0} & \textbf{60.75} & 278.8 \\
\bottomrule
\end{tabular}
\end{table}

Table~\ref{tab:robomimic} isolates primary-seed 3D representation gains from adaptive execution under identical 3,000-step budgets and static $N{=}10, h{=}10$ inference (four-seed validation in Sec.~\ref{sec:multiseed}). Across a $9\times$ scale span from SmolVLA to \pizerofive{}, \textbf{\htwenty{} \zerolin{}} lifts contact-heavy Hard-2 success by the exact same \textbf{+4.5\,pp} over Vanilla FT while ranking first overall on \pizerofive{} among five baselines, with gains concentrated on tight-clearance Square and ToolHang rather than already-high Lift and Can.

The gap across baselines reflects how each geometric module interacts with short post-training and inference structure. Because \zerolin{} injects an observation-only residual initialized at identity, it preserves pretrained VLM--action alignment from step zero while adding minimal parameters ($+0.305\%$ on SmolVLA; $+0.045\%$ on \pizerofive{}). Latency diverges by readout design: SmolVLA's 16-layer isolated KV readout is kernel-launch-bound ($+17.0\,$ms), whereas single-pass prefix pooling on \pizerofive{} preserves baseline chunk latency ($278.8$ vs.\ $279.6\,$ms).

\pagebreak[4]
By contrast, ELAN4D retains its control branch across every denoising step, slowing 3,000-step adaptation on SmolVLA while inflating per-step latency on both backbones; SpatialVLA-Ego3D's external depth features add memory overhead and perturb visual representations; and CorridorVLA matches our static average on SmolVLA yet degrades on \pizerofive{} without exposing an online 3D readout. Reusing the same SmolVLA \htwenty{} checkpoint with zero-shot \hmlp{} at $N{=}4$ (Sec.~\ref{sec:routing}) lifts ToolHang to $42.0\%$, surpassing every static $N{=}10$ baseline in Table~\ref{tab:robomimic} at $2.87\times$ speedup.

\subsection{Fixed-Horizon Low-NFE Robustness}
\label{sec:low_nfe}
\begin{figure}[t]
  \centering
  \includegraphics[width=0.79\textwidth]{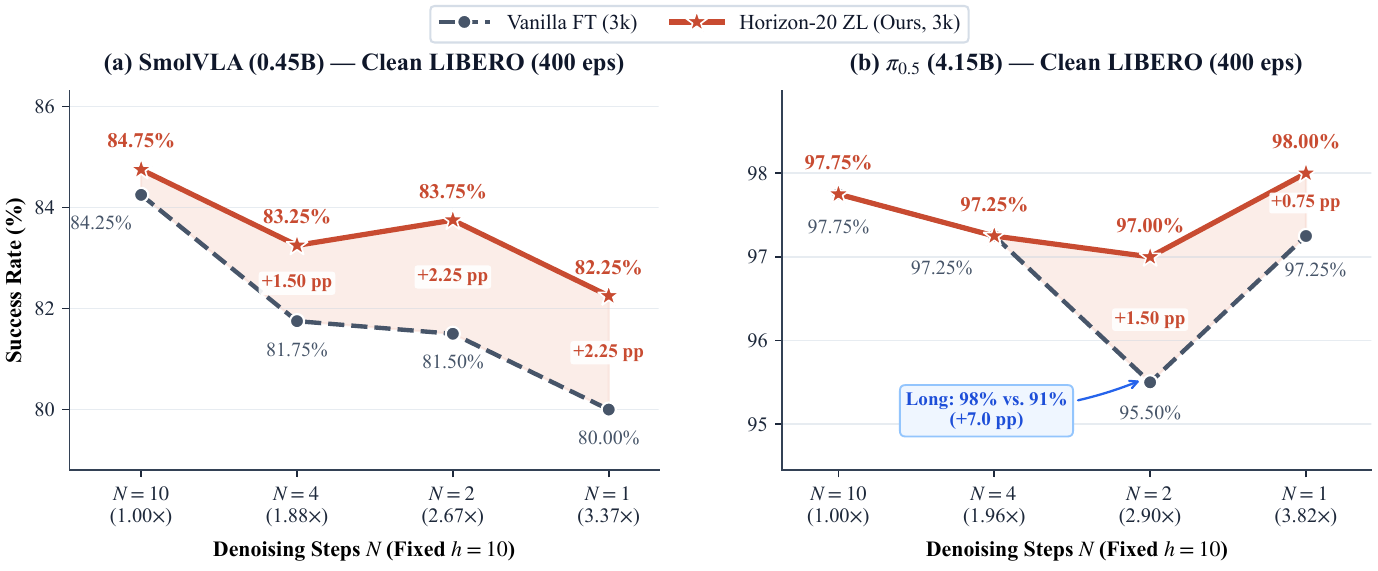}
  \caption{\textbf{Dual-backbone fixed-horizon low-NFE evaluation on Clean LIBERO} ($h{=}10$, 400 eps). (a)~SmolVLA \htwenty{} \zerolin{} stays above Vanilla FT across all $N$; (b)~\pizerofive{} saturates identically at $N{\in}\{10,4\}$ and holds positive margins at $N{\in}\{2,1\}$ (4-seed validation in Fig.~\ref{fig:multiseed}, Table~\ref{tab:multiseed}).}
  \label{fig:low_nfe}
\end{figure}

Holding execution horizon fixed at $h{=}10$ on Clean LIBERO, Fig.~\ref{fig:low_nfe} isolates how geometric anchoring affects aggressive Euler step reduction across both backbones. On SmolVLA, \textbf{\htwenty{} \zerolin{}} stays above Vanilla FT from four steps down to single-step denoising; on \pizerofive{}, both models saturate at high step budgets while \htwenty{} holds positive margins at $N{\in}\{2,1\}$, led by multi-stage LIBERO-Long. Because $\zaux(o_t)$ is noise-independent and enters prior to the velocity head, it anchors the initial flow direction already at $\tau{=}1$ without flow distillation, curbing biases that otherwise compound across sequential sub-goals.

\subsection{Zero-Shot Horizon Routing and \pizerofive{} Combined Acceleration}
\label{sec:routing}

\begin{figure}[t]
  \centering
  \includegraphics[width=0.73\textwidth]{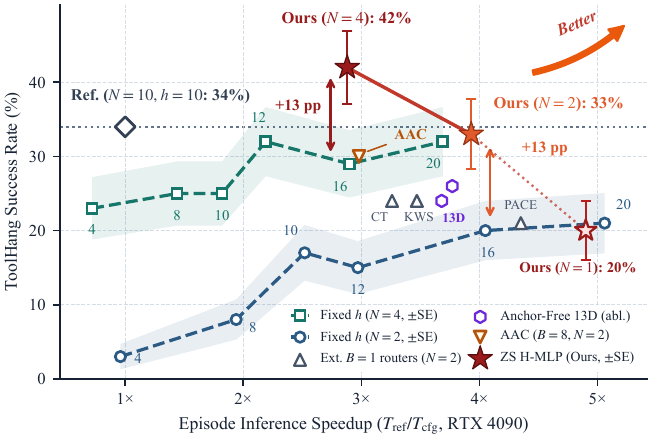}
  \caption{\textbf{Speedup--accuracy Pareto frontier on RoboMimic ToolHang} across 100 episodes with $1.25\,$mm clearance, sharing one SmolVLA \htwenty{} checkpoint (legend abbreviations: CT~=~ChunkTrust, H-MLP~=~\hmlp{}). Numbers along dashed curves denote fixed horizons $h\in\{4,8,10,12,16,20\}$, and error bands show $\pm 1$ binomial SE. Zero-shot single-sample \hmlp{} establishes an improved speed--accuracy Pareto frontier over static sweeps---gaining $+13.0\,$pp over call-matched $h{=}16$ at both $N{=}2$ and $N{=}4$---as well as $B{=}1$ SOTA routers, anchor-free 13D routing, and multi-sample AAC at $B{=}8$.}
  \label{fig:pareto}
\end{figure}

Table~\ref{tab:smolvla_routing} and Fig.~\ref{fig:pareto} evaluate zero-shot horizon routing on unseen ToolHang rollouts using the shared SmolVLA \htwenty{} checkpoint. Sweeping static execution horizons $h \in \{4,8,10,12,16,20\}$ exposes a structural few-step dilemma: short static horizons compound low-NFE Euler truncation error and repeatedly fracture smooth contact motion, whereas longer horizons saturate at an open-loop drift ceiling well below millimeter insertion tolerance.

Competing single-sample SOTA routers at $B{=}1$ only partly relieve this trade-off even with in-domain ToolHang calibration: PACE, KWS, adapted ChunkTrust, and zero-shot anchor-free 13D routing all plateau without an observation-side 3D spatial anchor, while AutoHorizon~\cite{wang2026autohorizon} collapses to $h_{\min}{=}4$ under SmolVLA's causal action mask (Appendix~\ref{app:hyper}). Multi-sample AAC ($B{=}8$) raises $N{=}2$ accuracy above $B{=}1$ baselines but requires $8\times$ batched denoising, in-domain calibration, and higher VLM call frequency.

Conditioning LIBERO-calibrated \textbf{\hmlp{}} ($B{=}1$) on $\tilde{\phi}_t$ establishes an improved speed--accuracy Pareto frontier (Fig.~\ref{fig:pareto}): at $N{=}2$ it outperforms every competing $N{=}2$ router in accuracy and strictly dominates KWS, ChunkTrust, anchor-free 13D, AAC, and all six static $N{=}4$ horizons (Table~\ref{tab:app_pareto}); at $N{=}4$ it surpasses even full-step $N{=}10$ nearly $3\times$ faster. A 200-episode paired $N{=}4$ timing control (Appendix~\ref{app:baselines}) rules out horizon-length confounders: distribution-matched random routing trails by $+8.0\,$pp ($32.5\%$ vs.\ $40.5\%$), while call-matched fixed $h{=}16$ ($29.5\%$, $p{=}0.025$) and fixed $h{=}10$ ($24.5\%$, $p{=}0.0003$) lag significantly---proving gains stem from \emph{when} $h$ contracts.

\begin{figure}[t]
  \centering
  \includegraphics[width=0.84\textwidth]{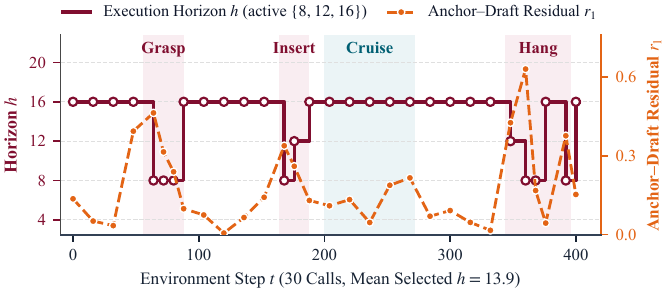}
  \caption{\textbf{Dual-axis anchor--draft 3D residual $r_1$ and adaptive horizon $h$ trace on ToolHang ($N{=}2$, $403$ steps, $30$ calls, mean selected $h{=}13.9$, final chunk truncated at episode completion).} Spikes in $r_1$ at stand grasping, insertion, and hanging trigger immediate contractions to $h{\in}\{8,12\}$, whereas free-space cruise and release sustain $h{=}16$.}
  \label{fig:trace}
\end{figure}

As visualized in Fig.~\ref{fig:trace}, these $N{=}2$ and $N{=}4$ gains arise directly from residual-driven phase modulation: spikes in step-1 consistency residual $r_1$ at stand grasping, frame insertion, and hook alignment trigger immediate contractions to $h{\in}\{8,12\}$, whereas low-$r_1$ free-space cruise sustains $h{=}16$ where fixed horizons stall. Single-step $N{=}1$ on undistilled SmolVLA falls below the $N{=}2$ static frontier due to 1-step Euler truncation, placing $N{\in}\{2,4\}$ as its effective low-NFE regime.

\begin{table}[t]
\centering
\caption{Zero-shot vs.\ in-domain calibrated low-NFE routing on RoboMimic ToolHang (100 episodes, shared SmolVLA \htwenty{} checkpoint; calibration protocol in Appendix~\ref{app:hyper}). Training-free baselines are calibrated on disjoint ToolHang data; ZS routers transfer zero-shot from LIBERO. Within the $N{=}2$ block, \textbf{bold}: best and $^*$: second-best in SR, Time, and Speedup; the bottom $N{=}4$ row bolds the overall highest SR.}
\label{tab:smolvla_routing}
\footnotesize
\renewcommand{\arraystretch}{1.02}
\setlength{\tabcolsep}{4.8pt}
\begin{tabular}{lccccc}
\toprule
Configuration (ToolHang, 100 eps) & \textbf{SR (\%)} & Calls & Avg $h$ & Time & Speedup (Amort.\ Hz) \\
\midrule
Ref.\ ($h{=}10, N{=}10$) & 34.0 & 62.5 & 10.0 & 11.73\,s & 1.00$\times$ (53.3\,Hz) \\
\midrule
Fixed $h{=}10, N{=}2$ & 17.0 & 66.1 & 10.0 & 4.64\,s & 2.53$\times$ (142.3\,Hz) \\
Fixed $h{=}20, N{=}2$ & 21.0 & 33.0 & 20.0 & \textbf{2.32\,s} & \textbf{5.06$\times$} (284.1\,Hz) \\
PACE (Calib.)~\cite{nie2026pace} + $N{=}2$ & 21.0 & 38.4 & 17.1 & 2.72\,s$^*$ & 4.32$\times^*$ (239.0\,Hz) \\
KWS (Cross-Attn)~\cite{xu2026kws} + $N{=}2$ & 24.0 & 48.0 & 13.7 & 3.37\,s & 3.47$\times$ (192.9\,Hz) \\
ChunkTrust (adapted)~\cite{huang2026chunktrust} + $N{=}2$ & 24.0 & 51.2 & 12.7 & 3.59\,s & 3.26$\times$ (179.9\,Hz) \\
AAC (adapted, $B{=}8$)~\cite{liang2026aac} + $N{=}2$ & 30.0$^*$ & 54.2 & 11.9 & 3.93\,s & 2.99$\times$ (162.4\,Hz) \\
ZS Anchor-Free 13D ($\lambda{=}1.10$) + $N{=}2$ & 24.0 & 44.9 & 14.6 & 3.20\,s & 3.67$\times$ (204.9\,Hz) \\
ZS Anchor-Free 13D ($\lambda{=}1.35$) + $N{=}2$ & 26.0 & 43.8 & 14.8 & 3.12\,s & 3.76$\times$ (205.2\,Hz) \\
\rowcolor{rowhl}
\textbf{ZS \hmlp{} ($B{=}1$) + $N{=}2$ (Ours)} & \textbf{33.0} & 42.0 & 15.0 & 2.99\,s & 3.92$\times$ (210.1\,Hz) \\
\midrule
\textbf{ZS \hmlp{} ($B{=}1$) + $N{=}4$ (Ours)} & \textbf{42.0} & 40.7 & 15.0 & 4.08\,s & 2.87$\times$ (148.5\,Hz) \\
ZS \hmlp{} ($B{=}1$) + $N{=}1$ (Ours) & 20.0 & 43.1 & 15.2 & 2.44\,s & 4.81$\times$ (268.6\,Hz) \\
\bottomrule
\end{tabular}
\end{table}

\begin{table}[t]
\centering
\caption{\pizerofive{} $2{\times}2$ combined acceleration on Clean LIBERO over 400 episodes, with RTX~4090 profiling in Table~\ref{tab:app_prof}. Speedup scales near-multiplicatively ($1.44{\times}3.84{=}5.53\times$ vs.\ \textbf{5.52$\times$}); Avg $h$ is call-weighted (per-episode $\bar{h}$ in Table~\ref{tab:app_lam_disent}). In SR, Time, and Speedup, \textbf{bold}: best, $^*$: second-best.}
\label{tab:pi05_ortho}
\small
\setlength{\tabcolsep}{6pt}
\begin{tabular}{lcccccc}
\toprule
Configuration (\pizerofive{} \htwenty{}, 400 eps) & $N$ & Avg $h$ & Calls & \textbf{SR (\%)} & Time & Speedup (Amort.\ Hz) \\
\midrule
Reference (Baseline) & 10 & 10.0 & 15.6 & 97.75 & 4.15\,s & 1.00$\times$ (37.6\,Hz) \\
+ \hmlp{} \emph{($h$-only)} & 10 & 14.9 & 10.8 & 97.75 & 2.88\,s & 1.44$\times$ (55.6\,Hz) \\
+ 1-NFE \emph{($N$-only)} & 1 & 10.0 & 15.5 & 98.00$^*$ & 1.08\,s$^*$ & 3.84$\times^*$ (143.4\,Hz) \\
\rowcolor{rowhl}
\textbf{+ Both ($2{\times}2$ Combined, Ours)} & 1 & 14.9 & 10.6 & \textbf{98.25} & \textbf{0.75\,s} & \textbf{5.52$\times$} (211.1\,Hz) \\
\bottomrule
\end{tabular}
\end{table}

\pagebreak[4]
Table~\ref{tab:pi05_ortho} isolates the $2{\times}2$ acceleration factorial on \pizerofive{} Clean LIBERO. Combining adaptive horizon extension with single-step denoising yields near-exact multiplicative scaling ($1.44{\times}3.84{=}5.53\times$ vs.\ observed \textbf{5.52$\times$}, \textbf{211.1\,Hz}) while preserving default-seed accuracy (\textbf{98.25\%} overall, \textbf{100\%} LIBERO-Long). This orthogonality stems from a runtime bottleneck shift verified in Table~\ref{tab:app_prof}: collapsing $N$ from $10$ to $1$ shrinks action-expert denoising by $10\times$, leaving VLM prefill dominant at $68.3\%$ of a 1-NFE chunk, which \hmlp{} then amortizes across smooth free-space transport while our masked prefix pooling head ($0.50\,$ms) and CPU router ($0.16\,$ms) add under $1\%$ chunk latency.

Notably, \hmlp{} preserves an identical call-weighted mean horizon ($14.9$) at $N{=}10$ and $N{=}1$, confirming that step-1 geometric routing remains depth-invariant even under single-step truncation. Sweeping the router cost weight $\lambda$ in Table~\ref{tab:app_lam_disent} further verifies smooth, monotonic cadence control with a unimodal success peak at our default setting. Because Clean LIBERO is already near saturation---see Table~\ref{tab:app_libero} for per-suite breakdowns---this factorial chiefly establishes clean runtime composability and stability at the 4.15B scale.

\pagebreak[4]
\subsection{Four-Seed Statistical Validation and Disentanglement}
\label{sec:multiseed}

\begin{figure}[t]
  \centering
  \includegraphics[width=0.90\textwidth]{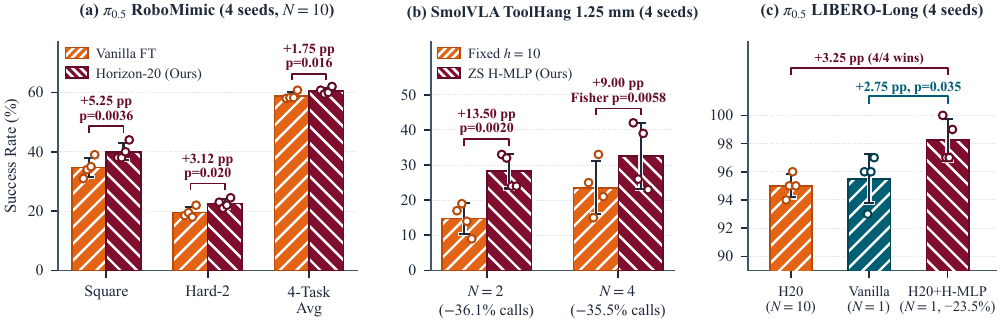}
  \caption{\textbf{Four-seed statistical validation across both backbones and benchmarks} (mean $\pm$ std, individual seeds; H20~=~\htwenty{}, H-MLP~=~\hmlp{}; protocol in Appendix~\ref{app:hyper}). (a)~\pizerofive{} RoboMimic PH ($N{=}10$) wins 4/4 seeds on Square, Hard-2, and 4-task avg ($p{=}0.0036, 0.020, 0.016$). (b)~SmolVLA ZS \hmlp{} on ToolHang wins 4/4 seeds at $N{=}2$ ($+13.50\,$pp, $p{=}0.0020$) and $N{=}4$ ($+9.00\,$pp, Fisher $p{=}0.0058$) while cutting calls $35.5\%$--$36.1\%$. (c)~\pizerofive{} LIBERO-Long ($N{=}1$) wins 4/4 seeds over 1-NFE Vanilla ($p{=}0.035$) and $N{=}10$ \htwenty{} ($-23.5\%$ calls).}
  \label{fig:multiseed}
\end{figure}

\begin{table}[t]
\centering
\caption{Four-Seed Post-Training Validation Organized by Core Claim (mean $\pm$ std across 4 independent seeds, aligned with Fig.~\ref{fig:multiseed}(a--c); seed lists and test protocol in Appendix~\ref{app:hyper}). Two-sided paired Student-$t$ $p$-values ($\mathrm{df}{=}3$, bold $p{<}0.05$); $^\dagger$pooled Fisher exact $p{=}0.0058$; shading marks 4/4 wins (blue: $p{<}0.05$; teal: $p{<}0.07$).}
\label{tab:multiseed}
\scriptsize
\renewcommand{\arraystretch}{1.06}
\setlength{\tabcolsep}{3.8pt}
\resizebox{\textwidth}{!}{%
\begin{tabular}{llcccc}
\toprule
Comparison / Setting & Metric & \textbf{Ours} & Baseline & $\Delta$ (Wins) & $p$ \\
\midrule
\multicolumn{6}{l}{\emph{\textbf{(a) Static 3D Anchoring Precision} ($N{=}10, h{=}10$; \htwenty{} vs.\ Vanilla FT, 4 seeds)}} \\
\rowcolor{rowhl}
\pizerofive{} RoboMimic PH & Square & \textbf{40.00$\pm$2.83} & 34.75$\pm$3.30 & \textbf{+5.25$\pm$1.26} (4/4) & \textbf{0.0036} \\
\pizerofive{} RoboMimic PH & ToolHang (1.25\,mm) & \textbf{5.25$\pm$1.89} & 4.25$\pm$2.22 & +1.00$\pm$1.83 (2/4, 1t) & 0.3534 \\
\rowcolor{rowhl}
\pizerofive{} RoboMimic PH & \textbf{Hard-2} (Sq+TH) & \textbf{22.62$\pm$1.49} & 19.50$\pm$1.78 & \textbf{+3.12$\pm$1.38} (4/4) & \textbf{0.0200} \\
\rowcolor{rowhl}
\pizerofive{} RoboMimic PH & \textbf{4-Task Avg} & \textbf{60.56$\pm$1.09} & 58.81$\pm$1.30 & \textbf{+1.75$\pm$0.71} (4/4) & \textbf{0.0158} \\
\pizerofive{} Clean LIBERO & 4-Suite Avg & \textbf{97.50$\pm$0.20} & 97.31$\pm$0.55 & +0.19 ($2.7\times$ tighter $\sigma$) & 0.3910 \\
\midrule
\multicolumn{6}{l}{\emph{\textbf{(b) Zero-Shot 3D Contact Routing} (SmolVLA RoboMimic PH; ZS \hmlp{} vs.\ Fixed $h{=}10$, 4 seeds)}} \\
\rowcolor{rowhl}
SmolVLA ($N{=}2$, $-36.1\%$ calls) & ToolHang (1.25\,mm) & \textbf{28.25$\pm$4.92} & 14.75$\pm$4.35 & \textbf{+13.50$\pm$2.65} (4/4) & \textbf{0.0020} \\
\rowcolor{subhl}
SmolVLA ($N{=}4$, $-35.5\%$ calls) & ToolHang (1.25\,mm) & \textbf{32.50$\pm$9.40} & 23.50$\pm$7.55 & \textbf{+9.00$\pm$6.48} (4/4) & 0.0691$^\dagger$ \\
SmolVLA ($N{=}2$, $-14.8\%$ calls) & Square ($\bar{h}{=}12.2$) & 34.25$\pm$3.77 & \textbf{35.25$\pm$1.71} & $-$1.00$\pm$2.58 (1/4, 1t) & 0.4950 \\
\midrule
\multicolumn{6}{l}{\emph{\textbf{(c) Low-NFE \& Combined Acceleration} ($N \in \{1, 2\}$, 4 seeds)}} \\
\pizerofive{} \htwenty{}+\hmlp{} vs.\ Van.\ ($N{=}1$) & LIBERO 4-Suite Avg ($-23.5\%$ calls) & \textbf{97.31$\pm$0.83} & 97.25$\pm$0.41 & +0.06$\pm$0.66 & 0.8614 \\
\rowcolor{rowhl}
\pizerofive{} \htwenty{}+\hmlp{} vs.\ Van.\ ($N{=}1$) & \textbf{LIBERO-Long} ($-23.5\%$ calls) & \textbf{98.25$\pm$1.50} & 95.50$\pm$1.73 & \textbf{+2.75$\pm$1.50} (4/4) & \textbf{0.0351} \\
\rowcolor{subhl}
\pizerofive{} \htwenty{}+\hmlp{} ($N{=}1$) vs.\ $N{=}10$ & \textbf{LIBERO-Long} & \textbf{98.25$\pm$1.50} & 95.00$\pm$0.82 & \textbf{+3.25$\pm$2.22} (4/4) & 0.0609 \\
SmolVLA \htwenty{} vs.\ Van.\ ($N{=}2$) & LIBERO 4-Suite Avg (sym.\ $h{=}10$) & \textbf{82.62$\pm$0.75} & 81.75$\pm$0.84 & +0.88$\pm$1.23 (3/4) & 0.2509 \\
\pizerofive{} \htwenty{} vs.\ Van.\ ($N{=}2$) & RoboMimic Square (fixed $h{=}10$) & \textbf{53.75$\pm$5.32} & 52.25$\pm$3.50 & +1.50$\pm$4.04 (2/4) & 0.5117 \\
\bottomrule
\end{tabular}%
}
\end{table}

Table~\ref{tab:multiseed} and Fig.~\ref{fig:multiseed} confirm that our core claims hold consistently across four independent post-training seeds on both backbones and both benchmarks. On \pizerofive{} RoboMimic PH, \htwenty{} \zerolin{} outperforms Vanilla FT on every seed across Square, Hard-2, and overall four-task average with statistically significant paired gains, while solving Lift across all rollouts and maintaining a positive $N{=}2$ mean margin on Square---the sole non-saturated, above-floor \pizerofive{} contact task; we discuss the router-weight transfer boundary in Appendix~\ref{app:extended}.

On SmolVLA, static $N{=}10$ gains over Vanilla FT narrow across seeds, averaging $34.00\%$ vs.\ $30.75\%$ on Square and $60.88\%$ vs.\ $60.31\%$ across all four tasks. This reveals a clear architectural contrast: whereas geometric anchoring directly sharpens static contact precision on the larger \pizerofive{} action expert, its dominant cross-seed payoff on compact SmolVLA is enabling zero-shot 3D horizon routing at low NFE. Across all four independently trained SmolVLA checkpoints on ToolHang, zero-shot \hmlp{} beats fixed $h{=}10$ on every seed at both $N{=}2$ and $N{=}4$ while cutting VLM calls by more than one third. Moreover, on unseen Square at $N{=}2$, the identical zero-shot router automatically contracts its 4-seed mean horizon from $\bar{h}{=}15.1$ on ToolHang down to $\bar{h}{=}12.2$, preserving statistical parity with fixed $h{=}10$ while still reducing VLM call frequency.

On Clean LIBERO, \pizerofive{} \htwenty{} at $N{=}10$ markedly tightens cross-seed variance relative to Vanilla FT ($2.7\times$ smaller $\sigma$), and symmetric four-seed $N{=}2$ validation on SmolVLA favors \htwenty{} on $3/4$ seeds. More importantly, pairing \htwenty{} with \hmlp{} on \pizerofive{} at $N{=}1$ cuts VLM calls substantially while lifting multi-stage LIBERO-Long to \textbf{98.25\%}, winning all four seeds over both 1-NFE Vanilla FT and its own 10-step reference: noise-independent 3D anchoring suppresses directional drift while phase-adaptive chunking removes redundant free-space replanning seams and preserves dense feedback at sub-task transitions. Controlled three-seed $N{=}1$ disentanglement in Table~\ref{tab:app_lam_disent} confirms that \hmlp{} delivers the entire call reduction while matching or improving LIBERO-Long success.

\subsection{Ablation Studies}
\label{sec:abl_inject}
\begin{figure}[t]
  \centering
  \includegraphics[width=0.92\textwidth]{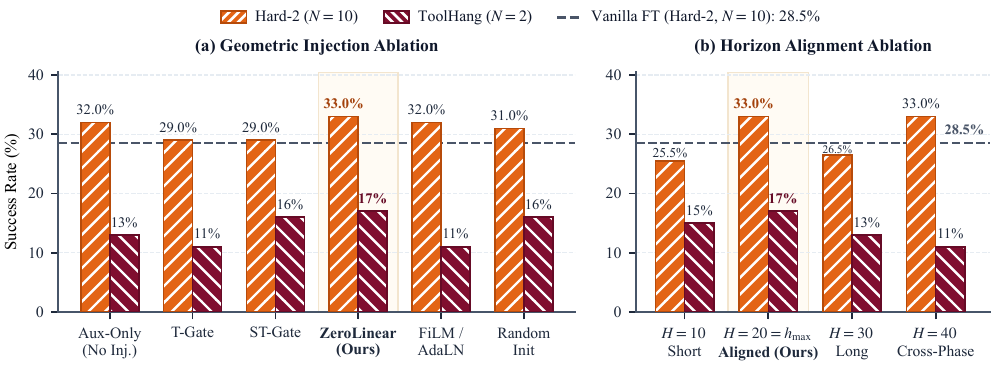}
  \caption{\textbf{SmolVLA RoboMimic Hard-2 injection-mechanism and horizon-alignment ablations} over 100 unseen episodes/task. (a)~Across all six conditioning mechanisms at $H{=}20$, additive \zerolin{} achieves the highest point estimates at $33.0\%$ static Hard-2 and $17\%$ $N{=}2, h{=}10$ ToolHang. (b)~Sweeping $H\in\{10,20,30,40\}$ confirms that aligned $H{=}h_{\max}{=}20$ delivers the strongest joint full-step and low-NFE performance.}
  \label{fig:inject}
\end{figure}

\textbf{Injection Mechanism, Horizon Alignment, and Cross-Scale Consistency.}
Fig.~\ref{fig:inject} dissects why additive zero-initialized conditioning and horizon alignment matter under short post-training. Across six conditioning designs on SmolVLA, additive \textbf{\zerolin{}} delivers the strongest joint full-step Hard-2 and low-NFE ToolHang performance by preserving pretrained velocity magnitudes while gradually injecting 3D corrections; multiplicative FiLM/AdaLN and time-gated modulations rescale activations and amplify $N{=}2$ Euler error. Sweeping $H \in \{10, 20, 30, 40\}$ peaks jointly at $H{=}h_{\max}{=}20$: shorter targets suffer local myopia, whereas $H{=}40$ blurs across manipulation sub-phases and degrades low-NFE ToolHang.

Table~\ref{tab:app_abl} confirms the identical ranking transfers to \pizerofive{}: omitting injection (Aux-Only) leaves the velocity field ungrounded, random additive init perturbs pretrained VLM--action alignment, and $H{\in}\{10,40\}$ truncates lookahead or smears sub-phases---each degrading Hard-2 relative to aligned \htwenty{} \zerolin{}. Likewise, SmolVLA $\lambda_{\mathrm{aux}}$ sweeps (Table~\ref{tab:app_abl}b) confirm moderate weight ($\lambda_{\mathrm{aux}}{=}0.10$) avoids under-anchoring and low-NFE over-regularization.

\begin{table}[t]
\centering
\caption{Offline Episode-Disjoint \hmlp{} Feature Ablation on LIBERO (3-seed mean, deduplicated 25 unique dims). Cost reduction $\mathrm{dc}\%$ ($\downarrow$, more negative is better) vs.\ mean-matched random routing; \textbf{bold}: best, $^*$: second-best.}
\label{tab:feat_ablation}
\small
\setlength{\tabcolsep}{6.0pt}
\begin{tabular}{lcccc}
\toprule
Feature Variant & \makecell{SmolVLA\\Clean $\downarrow$} & \makecell{SmolVLA\\OOD $\downarrow$} & \makecell{\pizerofive{}\\Clean $\downarrow$} & \makecell{\pizerofive{}\\OOD $\downarrow$} \\
\midrule
1.\ Kinematics-Only (13D) & $-2.73\%$ & $-0.62\%$ & $-3.55\%$ & $-3.13\%$ \\
2.\ + \htwenty{} 3D Geo, no $r_1$ (+11D) & $-8.25\%$ & $-2.44\%$ & $-9.04\%$ & $-4.97\%$ \\
3.\ + Step-1 $r_1$ (25 unique dims) & $-7.89\%$ & $-2.02\%$ & $-10.37\%$ & $-5.36\%$ \\
\rowcolor{rowhl}
\textbf{4.\ + $\zaux$ Full (OOD-Calib)} & $-12.15\%^*$ & \textbf{$-$5.95\%} & \textbf{$-$10.91\%} & \textbf{$-$5.55\%} \\
5.\ Full Clean-Only & \textbf{$-$12.84\%} & $-4.14\%^*$ & $-10.41\%^*$ & $-5.46\%^*$ \\
\bottomrule
\end{tabular}
\end{table}

\textbf{Router Feature Ablation and Cost-Weight Behavior.}
Table~\ref{tab:feat_ablation} shows why observation geometry and OOD pairing are both essential. Kinematics-only descriptors inspect draft smoothness alone and miss 3D drift whenever perturbed trajectories remain locally smooth. Adding $\dphat$, step-1 consistency $r_1$, and $\zaux$ exposes a scale contrast: on \pizerofive{}, stronger one-step flow lets $r_1$ and $\zaux$ improve clean and OOD routing monotonically (roughly tripling clean cost reduction), whereas on compact SmolVLA, fusing $\zaux$ stabilizes routing when one-step drafts degrade under visual shift.

Comparing rows~4 and~5 shows clean-only calibration overfits to clean appearance cues and degrades OOD routing on both backbones (and Clean on \pizerofive{}), whereas 1:1 synthetic-OOD pairing biases \hmlp{} toward perturbation-invariant geometry. Varying $\lambda$ (Table~\ref{tab:app_lam_disent}) yields monotonic cadence control with a unimodal success peak, and multi-seed disentanglement confirms call savings come directly from \hmlp{}.

\FloatBarrier
\section{Conclusion and Limitations}
\label{sec:conclusion}
\label{sec:limitations}

This work revisited a central tension in flow-matching VLAs: why millimeter contact precision and real-time speed have long demanded conflicting fixes---heavy 3D perception stacks versus distillation or rigid horizon--step trade-offs under VLM prefill ceilings. \textbf{GRACE-VLA} shows these goals are coupled rather than opposed. Grounding a frozen VLM with one observation-only forward-kinematics anchor at the adaptive horizon upper bound $h_{\max}$ resolves both: zero-initialized additive injection preserves pretrained alignment at initialization as it sharpens contact control and stabilizes few-step flow, while step-1 draft-to-anchor divergence turns that spatial prior into a transferable contact radar amortizing VLM prefill in cruise and restoring dense contact feedback.

Across a $9\times$ backbone span from SmolVLA to \pizerofive{}, multi-seed and timing-controlled audits confirm that this single distillation-free, depth-free principle delivers complementary payoffs across scale---tightening static contact alignment on larger action experts while unlocking zero-shot cross-domain routing and near-multiplicative $(N, h)$ speedup where VLM prefill dominates. More broadly, unifying representation grounding with online uncertainty estimation around shared physical anchors offers a lightweight, practical blueprint for real-time embodied control.

\textbf{Limitations and Future Work.}
Three boundaries motivate follow-up work: (i)~evaluations run in MuJoCo simulation on RoboMimic PH and LIBERO, leaving real-robot compliance, tactile sensing, and hardware latency jitter to physical validation; (ii)~our relative 3D descriptor assumes single-arm incremental control and a unimodal horizon-bound target, extensible to bimanual embodiments and multimodal heads; and (iii)~while masked prefix pooling adds only $0.50\,$ms ($0.7\%$ of 1-NFE) on \pizerofive{}, SmolVLA's isolated KV-query head adds $13.71\,$ms, motivating lighter single-pass readouts for compact VLAs. Code, configs, and checkpoints will be released upon publication.

\clearpage
{\footnotesize\linespread{0.96}\selectfont
\let\oldthebibliography\thebibliography
\renewcommand\thebibliography[1]{\oldthebibliography{#1}\setlength{\itemsep}{1.5pt}\setlength{\parskip}{0pt}}
\bibliographystyle{plain}
\bibliography{refs}
}

\clearpage
\appendix
\section{Experimental Protocol, Hyperparameters, and Descriptor Specification}
\label{app:hyper}
\textbf{Evaluation Protocol and Statistical Testing.}
On RoboMimic PH, each configuration is evaluated on 100 unseen episodes per task over seeds $100000\text{--}100099$, totaling $1{,}600$ episodes per method across four post-training seeds $\{42,123,456,789\}$ and $400$ episodes per configuration on ToolHang routing. On Clean LIBERO, each run covers all four suites over 400 unseen episodes per seed---$1{,}600$ episodes per configuration across seeds $\{1000,123,456,789\}$, where seed~1000 is LeRobot's official default. Within every backbone and seed, all methods share identical base weights, normalization statistics, 3,000-step budgets, and matched evaluation seeds. Paired $p$-values report two-sided Student-$t$ tests with $\mathrm{df}{=}3$, supplemented on $N{=}4$ ToolHang routing by pooled Fisher exact ($p{=}0.0058$) and one-sided $t$-test ($p{=}0.0346$). In Table~\ref{tab:smolvla_routing}, training-free baselines are calibrated strictly on 50 disjoint ToolHang demonstrations and 5 disjoint episodes from seeds $90000\text{--}90004$, targeting $\bar{h}{\approx}14.5$; AutoHorizon~\cite{wang2026autohorizon} is omitted because SmolVLA's causal action mask yields strictly lower-triangular action self-attention, pinning AutoHorizon's bidirectional center-of-mass pointer at the first token ($\mu_0{=}0$) and deterministically collapsing every call to $h_{\min}{=}4$. On ToolHang, Robosuite's \texttt{StandWithMount} geometry pairs a $10.0\,$mm inner square cavity---$12.0\,$mm outer width with $1.0\,$mm walls---with a $7.5\,$mm frame rod, yielding an exact $1.25\,$mm per-side insertion clearance.

\textbf{Architecture and Hyperparameters.}
Table~\ref{tab:app_hyper} consolidates all post-training, geometric anchoring, and router calibration hyperparameters. Across both backbones, offline forward-kinematics targets $\Delta p_{20}^{\mathrm{FK}}$ are computed once on CPU from recorded joint states, normalized by $\sigma_p{=}0.15\,$m, and stored as index-aligned \texttt{.npz} lookup tables. On SmolVLA, two learnable spatial queries attend exclusively to the frozen VLM KV cache via an isolated mask, followed by a 2-layer residual MLP of width 512 and bottleneck 256 and zero-initialized linear injection, adding $1.38\,$M parameters ($+0.305\%$). On \pizerofive{}, 4-head cross-attention from two learnable width-256 queries pools LayerNorm-normalized masked PaliGemma prefix tokens into $\zaux\in\mathbb{R}^{256}$ before zero-initialized injection into Gemma-300M, adding $1.85\,$M parameters ($+0.045\%$), while keeping trainable action-expert master weights in FP32 under BF16 autocast to prevent update underflow.

\begin{table}[h!]
\centering
\caption{Unified Architecture, Post-Training, Geometric Anchoring, and \hmlp{} Calibration Hyperparameters across SmolVLA and \pizerofive{}.}
\label{tab:app_hyper}
\scriptsize
\renewcommand{\arraystretch}{1.06}
\setlength{\tabcolsep}{4pt}
\begin{tabular*}{\textwidth}{@{\extracolsep{\fill}} >{\raggedright\arraybackslash}p{3.0cm} >{\raggedright\arraybackslash}p{6.75cm} >{\raggedright\arraybackslash}p{6.75cm} @{}}
\toprule
Hyperparameter & \textbf{SmolVLA} & \textbf{\pizerofive{}} \\
\midrule
Shared base checkpoint & 15k multi-task RoboMimic base; LIBERO base & 12k multi-task RoboMimic base; \pizerofive{} LIBERO base \\
Post-training budget & 3,000 steps (4 seeds: $\{42,123,456,789\}$ RM; $\{1000,123,456,789\}$ LIB.) & 3,000 steps (4 seeds: $\{42,123,456,789\}$ RM; $\{1000,123,456,789\}$ LIB.) \\
Effective batch size & 64 ($32 \times 2$ grad.\ accum.) & 80 ($8 \times 10$ RoboMimic); 16--32 (LIBERO) \\
Optimizer & AdamW ($(\beta_1,\beta_2){=}(0.9,0.95)$, $\mathrm{wd}{=}10^{-10}$, clip 10) & AdamW ($(\beta_1,\beta_2){=}(0.9,0.95)$, $\mathrm{wd}{=}0.01$, clip 10) \\
Precision \& freezing & BF16, frozen VLM, trainable action expert & BF16 autocast + FP32 expert master, frozen VLM \\
Expert LR schedule & $3{\times}10^{-5} \to 3{\times}10^{-6}$ (cosine, 150 warmup) & $2.5{\times}10^{-5} \to 2.5{\times}10^{-6}$ (cosine, 150 warmup) \\
Aux head LR multiplier & $10\times$ expert LR ($3{\times}10^{-4}$, trained from scratch) & $5\times$ expert LR ($1.25{\times}10^{-4}$, trained from scratch) \\
Observation \& chunk & Dual $256{\times}256$ RGB + 1 empty cam; $C{=}50$, $h_{\mathrm{ref}}{=}10$ & Dual $224{\times}224$ RGB (agent + wrist); $C{=}50$, $h_{\mathrm{ref}}{=}10$ \\
\htwenty{} FK anchor & $H{=}h_{\max}{=}20$, $\sigma_p{=}0.15\,$m, $\lambda_{\mathrm{aux}}{=}0.1$ & $H{=}h_{\max}{=}20$, $\sigma_p{=}0.15\,$m, $\lambda_{\mathrm{aux}}{=}0.1$ \\
Readout \& injection & 2 isolated KV queries + residual MLP (+1.38M, +0.305\%, 13.71\,ms) & 4-head masked prefix pooling (+1.85M, +0.045\%, 0.50\,ms) \\
Injection init & \zerolin{} additive ($W_{\mathrm{inj}}^{(0)}{=}\mathbf{0}, b_{\mathrm{inj}}^{(0)}{=}\mathbf{0}$) & \zerolin{} additive ($W_{\mathrm{inj}}^{(0)}{=}\mathbf{0}, b_{\mathrm{inj}}^{(0)}{=}\mathbf{0}$) \\
\midrule
\hmlp{} architecture & CPU MLP $d_{\mathrm{in}}{\to}64{\to}64{\to}5$, $\mathcal{H}{=}\{4,8,12,16,20\}$ ($0.09\,$ms) & CPU MLP $d_{\mathrm{in}}{\to}64{\to}64{\to}5$, $\mathcal{H}{=}\{4,8,12,16,20\}$ ($0.16\,$ms) \\
Router calibration & 3,088 Clean+OOD LIBERO frames (80/20 ep-disjoint), AdamW $\mathrm{lr}{=}3{\times}10^{-3}$, 350 epochs & 2,398 Clean+OOD LIBERO frames (80/20 ep-disjoint), AdamW $\mathrm{lr}{=}3{\times}10^{-3}$, 350 epochs \\
Router loss weights & $\lambda{=}1.10$, entropy weight $\beta{=}0.01$ & $\lambda{=}1.40$, entropy weight $\beta{=}0.01$ \\
\bottomrule
\end{tabular*}
\end{table}

Table~\ref{tab:app_geo} details the 26-element relative 3D descriptor $\phi_t$ (25 unique quantities due to a duplicated endpoint-distance entry in Group~2; time steps are 0-indexed and action components are 1-indexed throughout). Synthetic-OOD router calibration pairs each Clean LIBERO frame 1:1 with brightness, contrast, blur, and Gaussian visual perturbations across an 80\%/20\% episode-disjoint split by $(\mathrm{task\_id}, \mathrm{episode\_id})$.

\begin{table}[t]
\centering
\caption{Breakdown of the 26-Element Relative 3D Descriptor $\phi_t$ (25 Unique Dims). Group~2 duplicates $\|\tilde{p}_{20}-\dphat\|_2/0.15$ as $r_1$; Groups~3--4 form the 13D anchor-free kinematics subset in Table~\ref{tab:feat_ablation}.}
\label{tab:app_geo}
\scriptsize
\renewcommand{\arraystretch}{1.01}
\setlength{\tabcolsep}{4pt}
\begin{tabular*}{\textwidth}{@{\extracolsep{\fill}} >{\raggedright\arraybackslash}p{3.5cm} c >{\raggedright\arraybackslash}p{11.5cm} @{}}
\toprule
Physical Group & Dim & Exact Quantities Extracted from $\dphat$ and Step-1 Draft $A^{(1)}$ \\
\midrule
1.\ 3D Boundary Anchor & 5 & Base-frame $\dphat / 0.15 \in \mathbb{R}^3$, $\|\dphat\|_2 / 0.15$, $\log(1 + \|\dphat\|_2 / 0.15)$ \\
2.\ Geometry \& Step-1 Residual & 8 (7 uniq.) & Normal-plane trigger, miss distance ($\mathrm{mm}/50$), $h_{\mathrm{np}}/20$, $\min_k \|\tilde{p}_k{-}\dphat\|_2/0.15$, $\|\tilde{p}_{20}{-}\dphat\|_2/0.15$ (duplicated as $r_1$), $k^*/20$, 5-step approach cosine \\
3.\ Speed, Troughs \& Step-1 Norm & 7 & Mean speed ($0{:}9$, $10{:}19$), $\min$/$\max$ speed, PACE valley contrast, $h_{\mathrm{pace}}/20$, $\|v_{1,\,0:9,\,1:3}\|_F/10$ \\
4.\ Curvature, Gripper \& Rot. & 6 & $h_{\mathrm{curv}}/20$, max turning angle (rad), $g_0$, $\max |g{-}g_0|$, first flip $k_{\mathrm{flip}}/20$, summed rot.\ norm \\
\bottomrule
\end{tabular*}
\end{table}

\section{RTX~4090 Component Profiling and ToolHang Pareto Sweep}
\label{app:baselines}
\textbf{Pure-Idle RTX~4090 Component Profiling.}
Table~\ref{tab:app_prof} reports idle RTX~4090 latencies (PyTorch~2.7.0, CUDA~12.8, SDPA, $b{=}1$, BF16, 60-trial medians) and 500-trial CPU router timings. Each backbone is profiled end-to-end on a single dedicated RTX~4090 host: all SmolVLA tables (Tables~\ref{tab:robomimic}, \ref{tab:smolvla_routing}, \ref{tab:app_prof}, \ref{tab:app_pareto}) on Host~B (driver 580.105.08), and all \pizerofive{} tables (Tables~\ref{tab:robomimic}, \ref{tab:pi05_ortho}, \ref{tab:app_prof}) on Host~A (driver 580.142), yielding sub-1\% wrapper difference on SmolVLA ($189.4$ vs.\ $187.6\,$ms).

\begin{table}[h!]
\centering
\caption{Pure-Idle Single RTX~4090 (24\,GB) Component Latency (SDPA, 60-Trial Median), CPU Router Timings (500-Trial Median), and Same-Host 5-Architecture Chunk Profiling (Table~\ref{tab:robomimic}; all SmolVLA on Host~B, all \pizerofive{} on Host~A).}
\label{tab:app_prof}
\footnotesize
\renewcommand{\arraystretch}{1.01}
\setlength{\tabcolsep}{6pt}
\begin{tabular*}{\textwidth}{@{\extracolsep{\fill}}lcc@{}}
\toprule
Metric (Idle RTX~4090, $b{=}1$, BF16) & \textbf{SmolVLA (Host~B)} & \textbf{\pizerofive{} (Host~A)} \\
\midrule
Total / Aux parameters & 451.4M / +1.38M (+0.305\%) & 4,145.3M / +1.85M (+0.045\%) \\
Peak VRAM (SDPA) & 932.4\,MB & 9,096.1\,MB \\
VLM Prefill + KV Cache & 27.14\,ms (48.9\% of 1-NFE) & 47.63\,ms (\textbf{68.3\%} of 1-NFE) \\
\htwenty{} Head + \zerolin{} & 13.71\,ms (24.7\% of 1-NFE) & \textbf{0.50\,ms} (0.7\% of 1-NFE) \\
Denoise ($N{=}10 / 4 / 2 / 1$, ms) & 146.8 / 58.3 / 29.3 / 14.7 & 217.9 / 87.5 / 43.7 / 21.6 \\
Total Chunk (\htwenty{}, $N{=}10 / 4 / 2 / 1$, ms) & 187.6 / 99.2 / 70.2 / 55.5 & 266.1 / 135.6 / 91.8 / 69.7 \\
Total Chunk (Vanilla, $N{=}10 / 4 / 2 / 1$, ms) & 170.6 / 84.2 / 55.7 / 41.5 & 265.6 / 135.1 / 91.3 / 69.2 \\
Amortized Hz (Episode Speedup, $N{=}10 \to$ accel.) & 53.3 $\to$ 210.1\,Hz (3.92$\times$) & 37.6 $\to$ 211.1\,Hz (5.52$\times$) \\
\midrule
\multicolumn{3}{@{}p{\textwidth}@{}}{\scriptsize\textbf{CPU \hmlp{} (1-thread):} $0.085\,$ms (Host~B, 25d) $|$ $0.158\,$ms (Host~A, +$\zaux$) $|$ $1.00\text{--}1.06\,$ms incl.\ descriptor.\quad\textbf{SmolVLA 5-Arch Idle (Host~B, $N{=}10$, Table~\ref{tab:robomimic}):} Vanilla $172.4$, CorridorVLA $173.4$, Ego3D $187.0$ (+206.4\,MB), \htwenty{} $189.4$, ELAN4D $229.0\,$ms (+56.5\,ms; end-to-end wrapper adds $1.8\,$ms over component sums).\quad\textbf{\pizerofive{} 5-Arch Paired Idle (Host~A, $N{=}10/1$):} Vanilla $279.6/75.7$, CorridorVLA $278.3/75.9$, \htwenty{} $278.8/76.0$, Ego3D $282.8/79.8$ (+200\,MB), ELAN4D $361.0/84.5\,$ms (wrapper adds $\approx 13\,$ms over component sums).} \\
\bottomrule
\end{tabular*}
\end{table}

\textbf{Complete 6-Point Fixed-Horizon Pareto Sweep and Timing Control.}
Table~\ref{tab:app_pareto} records Fig.~\ref{fig:pareto}'s exact 6-point sweep at $N{\in}\{2,4\}$. On 200 paired $N{=}4$ ToolHang episodes (seeds $100000\text{--}100199$), ZS \hmlp{} achieves $40.5\%$ ($41.0$ calls, $\bar{h}{=}15.0$) vs.\ distribution-matched random routing at $32.5\%$ ($42.0$ calls, $p{=}0.0888$), fixed $h{=}16$ at $29.5\%$ ($p{=}0.0246$), and fixed $h{=}10$ at $24.5\%$ ($p{=}0.0003$).

\begin{table}[h!]
\centering
\caption{Complete 6-Point Fixed-Horizon Pareto Sweep on RoboMimic ToolHang across 100 unseen episodes (seeds $100000\text{--}100099$) sharing one SmolVLA \htwenty{} checkpoint on Pure-Idle RTX~4090 Host~B SDPA; ref.\ $N{=}10, h{=}10$: $34.0\%$, $62.5$ calls, $11.73\,$s ($1.00\times$). At $N{=}4$, ZS \hmlp{} ($42.0\%$) beats fixed $h{=}10$ ($25.0\%$, McNemar $p{=}0.0095$) and fixed $h{=}16$ (200-ep paired $p{=}0.0246$). Exact data in Fig.~\ref{fig:pareto}.}
\label{tab:app_pareto}
\footnotesize
\renewcommand{\arraystretch}{0.99}
\setlength{\tabcolsep}{7.5pt}
\begin{tabularx}{\textwidth}{>{\raggedright\arraybackslash}Xcccc|cccc}
\toprule
& \multicolumn{4}{c|}{\textbf{$N{=}2$ ($70.2\,$ms/chunk)}} & \multicolumn{4}{c}{\textbf{$N{=}4$ ($99.2\,$ms/chunk)}} \\
Horizon Config & \textbf{SR (\%)} & Calls & Time & Speedup & \textbf{SR (\%)} & Calls & Time & Speedup \\
\midrule
Fixed $h{=}4$ & 3.0 & 173.5 & 12.18\,s & 0.96$\times$ & 23.0 & 162.4 & 16.10\,s & 0.73$\times$ \\
Fixed $h{=}8$ & 8.0 & 85.9 & 6.03\,s & 1.94$\times$ & 25.0 & 81.1 & 8.04\,s & 1.46$\times$ \\
Fixed $h{=}10$ & 17.0 & 66.1 & 4.64\,s & 2.53$\times$ & 25.0 & 64.5 & 6.40\,s & 1.83$\times$ \\
Fixed $h{=}12$ & 15.0 & 56.2 & 3.94\,s & 2.97$\times$ & 32.0 & 53.6 & 5.32\,s & 2.21$\times$ \\
Fixed $h{=}16$ & 20.0 & 41.2 & 2.89\,s & 4.05$\times$ & 29.0 & 40.4 & 4.01\,s & 2.93$\times$ \\
Fixed $h{=}20$ & 21.0 & 33.0 & 2.32\,s & 5.06$\times$ & 32.0 & 31.7 & 3.14\,s & 3.73$\times$ \\
\rowcolor{rowhl}
\textbf{ZS \hmlp{} (Ours)} & \textbf{33.0} & 42.0 & 2.99\,s & 3.92$\times$ & \textbf{42.0} & 40.7 & 4.08\,s & 2.87$\times$ \\
\bottomrule
\end{tabularx}
\end{table}

\clearpage
\section{Extended Ablations, Sensitivity Sweeps, and Per-Suite Breakdowns}
\label{app:extended}
For complete reproducibility, Tables~\ref{tab:app_abl}--\ref{tab:app_libero} record the exact numeric values underlying the cross-scale architectural and horizon ablations, router cost-weight sensitivity and three-seed disentanglement studies, and per-suite Clean LIBERO low-NFE breakdowns summarized in Section~\ref{sec:exp}. As a zero-shot boundary check on router weight selection relative to the four-seed fixed-$h{=}10$ baseline in Table~\ref{tab:multiseed}, transferring the aggressive $\lambda{=}1.65$ LIBERO router directly to short-cruise \pizerofive{} Square drops $N{=}2$ accuracy from $53.75\%$ to $42.75\%$, illustrating why zero-shot contact routing on SmolVLA uses the more balanced $\lambda{=}1.10$ weight (preserving Square parity while lifting ToolHang in Table~\ref{tab:multiseed}).

{\captionsetup{font=footnotesize,labelfont=bf,skip=3.5pt}
\setlength{\intextsep}{8pt plus 2pt minus 2pt}
\begin{table}[h!]
\centering
\caption{Extended \pizerofive{} RoboMimic Architectural \& Horizon Ablations at $N{=}10, h{=}10$ (top) and SmolVLA Auxiliary Loss Weight $\lambda_{\mathrm{aux}}$ Sensitivity at $N{=}10$ static and $N{=}2, h{=}10$ ToolHang (bottom), evaluated over 100 unseen episodes/task under a 3,000-step budget.}
\label{tab:app_abl}
\footnotesize
\renewcommand{\arraystretch}{1.02}
\setlength{\tabcolsep}{9pt}
\begin{tabularx}{\textwidth}{>{\raggedright\arraybackslash}Xcccccc}
\toprule
\multicolumn{7}{l}{\emph{\textbf{(a)~\pizerofive{}} --- Architectural \& Horizon Ablations ($N{=}10, h{=}10$)}} \\
Variant (100 eps/task) & Lift & Can & Square & ToolHang & \textbf{Hard-2} & \textbf{Avg} \\
\midrule
\rowcolor{rowhl}
\textbf{\htwenty{} \zerolin{} (Ours)} & \textbf{100} & \textbf{97} & 38 & \textbf{8} & \textbf{23.0} & \textbf{60.75} \\
Aux-Only (No Injection) & \textbf{100} & 94 & 34 & 1 & 17.5 & 57.25 \\
Rand-Init Additive & 98 & 93 & 33 & 3 & 18.0 & 56.75 \\
Horizon-10 \zerolin{} & \textbf{100} & \textbf{97} & \textbf{39} & 5 & 22.0 & 60.25 \\
Horizon-40 \zerolin{} & \textbf{100} & 96 & 35 & 5 & 20.0 & 59.00 \\
\bottomrule
\end{tabularx}

\vspace{3pt}
\setlength{\tabcolsep}{7pt}
\begin{tabularx}{\textwidth}{>{\raggedright\arraybackslash}Xccccccc}
\toprule
\multicolumn{8}{l}{\emph{\textbf{(b)~SmolVLA} --- Auxiliary Weight $\lambda_{\mathrm{aux}}$ Sensitivity ($N{=}10$ static \& $N{=}2, h{=}10$ ToolHang)}} \\
Weight $\lambda_{\mathrm{aux}}$ (100 eps/task) & Lift & Can & Square & ToolHang & \textbf{Hard-2} & \textbf{Avg} & ToolHang ($N{=}2$) \\
\midrule
$\lambda_{\mathrm{aux}}{=}0.03$ & 92 & 82 & 33 & 28 & 30.5 & 58.75 & 13.0 \\
\rowcolor{rowhl}
\textbf{$\lambda_{\mathrm{aux}}{=}0.10$ (Default)} & 92 & \textbf{89} & 32 & 34 & \textbf{33.0} & 61.75 & 17.0 \\
$\lambda_{\mathrm{aux}}{=}0.30$ & 94 & 87 & 26 & \textbf{35} & 30.5 & 60.50 & \textbf{18.0} \\
$\lambda_{\mathrm{aux}}{=}1.00$ & \textbf{95} & 88 & \textbf{35} & 31 & \textbf{33.0} & \textbf{62.25} & 10.0 \\
\bottomrule
\end{tabularx}
\end{table}

\begin{table}[h!]
\centering
\caption{\pizerofive{} Clean LIBERO (400 eps) Router Cost-Weight $\lambda$ Sensitivity at $N{=}1$ (left, seed 1000; $\bar{h}$ reports per-episode mean selected horizon) and Controlled 3-Seed $N{=}1$ Disentanglement Isolating \hmlp{} from \htwenty{} Fixed $h{=}10$ (right, seeds $\{1000,456,789\}$). Blue marks default $\lambda{=}1.40$; teal marks routed rows.}
\label{tab:app_lam_disent}
\footnotesize
\renewcommand{\arraystretch}{1.02}
\setlength{\tabcolsep}{4.5pt}
\resizebox{\textwidth}{!}{%
\begin{tabular}{lcccc|llccc}
\toprule
\multicolumn{5}{c|}{\textbf{Router Cost-Weight $\lambda$ Sweep ($N{=}1$, seed 1000)}} & \multicolumn{5}{c}{\textbf{Controlled 3-Seed $N{=}1$ Disentanglement}} \\
Weight $\lambda$ & \textbf{Avg (\%)} & Long & Calls & $\bar{h}$ & Seed / Method ($N{=}1$) & \textbf{Avg (\%)} & Long & Calls & $\Delta$Calls \\
\midrule
$\lambda{=}0.50$ & 96.00 & 96.0 & 19.22 & 8.24 & s1000 \htwenty{} Fixed $h{=}10$ & 98.00 & 97.0 & 15.54 & --- \\
$\lambda{=}0.80$ & 97.00 & 96.0 & 13.68 & 11.53 & \cellcolor{subhl}s1000 \htwenty{} + \hmlp{} & \cellcolor{subhl}\textbf{98.25} & \cellcolor{subhl}\textbf{100.0} & \cellcolor{subhl}\textbf{10.63} & \cellcolor{subhl}\textbf{$-$31.6\%} \\
$\lambda{=}1.10$ & 97.25 & 98.0 & 12.00 & 13.19 & s456 \htwenty{} Fixed $h{=}10$ & 97.25 & 97.0 & 15.73 & --- \\
\cellcolor{rowhl}\textbf{$\lambda{=}1.40$ (Def.)} & \cellcolor{rowhl}\textbf{98.25} & \cellcolor{rowhl}\textbf{100.0} & \cellcolor{rowhl}10.63 & \cellcolor{rowhl}14.71 & \cellcolor{subhl}s456 \htwenty{} + \hmlp{} & \cellcolor{subhl}97.25 & \cellcolor{subhl}97.0 & \cellcolor{subhl}\textbf{12.48} & \cellcolor{subhl}\textbf{$-$20.7\%} \\
$\lambda{=}2.00$ & 96.00 & 94.0 & \textbf{10.10} & 15.97 & s789 \htwenty{} Fixed $h{=}10$ & 97.00 & 96.0 & 16.00 & --- \\
\multicolumn{5}{c|}{\emph{Monotonic $\bar{h}$ / call control; unimodal peak at $\lambda{=}1.40$.}} & \cellcolor{subhl}s789 \htwenty{} + \hmlp{} & \cellcolor{subhl}\textbf{97.50} & \cellcolor{subhl}\textbf{99.0} & \cellcolor{subhl}\textbf{12.30} & \cellcolor{subhl}\textbf{$-$23.1\%} \\
\bottomrule
\end{tabular}%
}
\end{table}

\begin{table}[h!]
\centering
\caption{\pizerofive{} Clean LIBERO 400-Episode Per-Suite Low-NFE Breakdown at default seed 1000 and $h{=}10$; teal and blue shading highlight positive low-NFE \htwenty{} gains at $N{=}2$ and $N{=}1$.}
\label{tab:app_libero}
\footnotesize
\renewcommand{\arraystretch}{1.02}
\setlength{\tabcolsep}{7pt}
\begin{tabularx}{\textwidth}{>{\raggedright\arraybackslash}Xcccccc}
\toprule
Configuration (\pizerofive{}, 400 eps) & Spatial & Object & Goal & Long & \textbf{All} & $\Delta$ \\
\midrule
Pretrained ($N{=}10, h{=}10$) & 98.0 & \textbf{100.0} & 96.0 & 95.0 & 97.25 & --- \\
Vanilla FT ($N{=}10, h{=}10$) & 99.0 & 99.0 & 97.0 & 96.0 & 97.75 & --- \\
\textbf{\htwenty{}} ($N{=}10, h{=}10$) & 99.0 & \textbf{100.0} & \textbf{98.0} & 94.0 & 97.75 & $0.00$ \\
Vanilla FT ($N{=}4, h{=}10$) & \textbf{100.0} & \textbf{100.0} & 94.0 & 95.0 & 97.25 & --- \\
\textbf{\htwenty{}} ($N{=}4, h{=}10$) & 99.0 & 98.0 & 95.0 & 97.0 & 97.25 & $0.00$ \\
Vanilla FT ($N{=}2, h{=}10$) & 98.0 & 98.0 & 95.0 & 91.0 & 95.50 & --- \\
\rowcolor{subhl}
\textbf{\htwenty{}} ($N{=}2, h{=}10$) & 97.0 & 99.0 & 94.0 & \textbf{98.0} & 97.00 & \textbf{+1.50} \\
Vanilla FT ($N{=}1, h{=}10$) & \textbf{100.0} & 99.0 & 94.0 & 96.0 & 97.25 & --- \\
\rowcolor{rowhl}
\textbf{\htwenty{}} ($N{=}1, h{=}10$) & 99.0 & \textbf{100.0} & 96.0 & 97.0 & \textbf{98.00} & \textbf{+0.75} \\
\bottomrule
\end{tabularx}
\end{table}
}

\end{document}